\documentclass[conference]{IEEEtran}
\IEEEoverridecommandlockouts
\usepackage{cite}
\usepackage{amsmath,amssymb,amsfonts}
\usepackage{algorithmic}
\usepackage{graphicx}
\usepackage{multirow}
\usepackage{textcomp}
\usepackage{adjustbox}

\usepackage[table,xcdraw]{xcolor}
\definecolor{mycustomcolor}{RGB}{0, 195, 255} 
\usepackage{tikz}
\usetikzlibrary{calc,spy}

\newcommand{\autospy}[8]{
\begin{tikzpicture}[
    spy using outlines={
        rectangle,
        magnification=#2,
        size=#3,
        connect spies,
        every spy on node/.style={draw=#8,thin},
        every spy in node/.style={draw=#8,thin},
        every spy connection path/.style={draw=#8,thin}
    },#8
]	
    \node[inner sep=0pt] (img) {\includegraphics[width=#6]{#1}};
    
    \coordinate (zoomcenter) at (#4,#5);

    \ifnum#7=0
        \spy on (zoomcenter) in node [left,fill=white] 
            at ({(#3)+(-0.5)*(#6)}, {(0.5)*(#3)+(-0.5)*(#6)});
    \else\ifnum#7=1
        \spy on (zoomcenter) in node [left,fill=white] 
            at ({(0.5)*(#6)}, {(0.5)*(#3)+(-0.5)*(#6)});
    \else\ifnum#7=2
        \spy on (zoomcenter) in node [left,fill=white] 
            at ({(0.5)*(#6)}, {(-0.5)*(#3)+(0.5)*(#6)});
    \else
        \spy on (zoomcenter) in node [left,fill=white] 
            at ({(#3)+(-0.5)*(#6)}, {(-0.5)*(#3)+(0.5)*(#6)});
    \fi\fi\fi

\end{tikzpicture}
}

\newcommand{\eg}{\textit{e}.\textit{g}.}
\newcommand{\ie}{\textit{i}.\textit{e}.}

\def\BibTeX{{\rm B\kern-.05em{\sc i\kern-.025em b}\kern-.08em
    T\kern-.1667em\lower.7ex\hbox{E}\kern-.125emX}}
\begin{document}

%\title{Lightweight Watermark-Rendering Model\\}
%\title{Using Image Signal Processor for Watermarking to create Secured Pipelines on the Edge of Sensors}
% \title{Using Image Signal Processor for Watermarking to create Secured Rendering  Pipelines on Imagers}
%\title{Using Image Signal Processor for Watermarking for Secured Rendering  Pipelines on Imagers}
%\title{Embedding Watermarking in CNN-based ISP for Secured Rendering  Pipelines on Imagers}
%\title{WISP: A Lightweight RAW-to-Watermarked-RGB ISP for Secure Rendering Pipelines on Imagers}
    \title{WISP: A Lightweight RAW-to-Watermarked-RGB ISP Toward Secure Rendering Pipelines on Imagers}
% \author{\IEEEauthorblockN{1\textsuperscript{st}Pierre Helas}
% \IEEEauthorblockA{\textit{CEA-Leti} \\
% \textit{Univ Grenoble-Alpes}\\
% Grenoble, France \\
% pierre.helas@cea.fr}
% \and
% \IEEEauthorblockN{2\textsuperscript{nd} William Guicquero}
% \IEEEauthorblockA{\textit{CEA-Leti} \\
% \textit{Univ Grenoble-Alpes}\\
% Grenoble, France \\
% william.guicquero@cea.fr}
% \and
% \IEEEauthorblockN{3\textsuperscript{rd} William Puech}
% \IEEEauthorblockA{\textit{LIRMM} \\
% \textit{Univ Montpellier, CNRS}\\
% Montpellier, France \\
% william.puech@lirmm.fr}}

\author{
\IEEEauthorblockN{Pierre Helas\IEEEauthorrefmark{1},
                  William Guicquero\IEEEauthorrefmark{1},
                  William Puech\IEEEauthorrefmark{2}}
\IEEEauthorblockA{\IEEEauthorrefmark{1}Univ Grenoble-Alpes, CEA-Leti, Grenoble, France}
\IEEEauthorblockA{\IEEEauthorrefmark{2} LIRMM, Univ Montpellier, CNRS, Montpellier, France \\
Email: \{pierre.helas, william.guicquero\}@cea.fr}
}

\maketitle

\begin{abstract}

The widespread use and manipulation of digital images underscore the need for ownership protection and authentication. Traditional watermarking methods struggle to balance imperceptibility, capacity, robustness, and edge device computational complexity. This paper introduces WISP, a novel end-to-end RAW-to-watermarked-RGB processing pipeline, merging Image Signal Processing (ISP) and watermark embedding into a single, lightweight model. By eliminating the need for a dedicated watermark encoder, WISP embeds 100-bit messages with only 17k parameters, achieving near-baseline rendering quality  (+0.13 dB PSNR, -2.58 MUSIQ score) while ensuring robustness against JPEG compression, noise, and color distortions. Our approach reduces the number of parameters deployed on edge devices by 100× compared to cascaded ISP-watermarking pipelines, bridging the gap for future on-device integration.
\end{abstract}


\section{Introduction}

Digital images' ease of copying, modification, and redistribution intensifies the need for reliable ownership protection and source authentication. While metadata provides valuable information about an image's origin, it is often altered during sharing to protect privacy or streamline processing. Digital watermarking addresses this challenge by embedding an imperceptible message directly into the image content, enabling ownership verification or tampering detection~\cite{cox2008digital}. However, designing an effective watermarking scheme requires balancing three competing requirements: imperceptibility (to preserve image quality), capacity (to carry meaningful information), and robustness (to resist processing attacks such as JPEG compression, noise, or color changes). In resource-constrained computing environments, computational complexity emerges as an additional requirement.\\
Early spatial-domain~\cite{vanschyndel1994} and transform-domain~\cite{cox1997,barni2001} watermarking techniques achieve low-complexity and imperceptibility but are fragile against combined or aggressive attacks~\cite{petitcolas1998}. Deep learning has addressed this by simulating distortions, noise and image manipulations during training. Encoder--Decoder networks therefore learn to embed nearly invisible messages that are robust to a wide range of attacks~\cite{hidden,stegastamp}. However, computational complexity is rarely monitored, leading to robust methods that rely on heavy encoder architectures~\cite{stegastamp}, which hinders edge deployment.

%Il manque le fait que les target (pour le rawtorgb) sont pas contraintes alors que les raw si
In parallel, deep learning has been used to replace Image Signal Processing (ISP) pipelines, which aim to convert RAW image sensor data into display-ready RGB images. Traditional ISPs rely on handcrafted operations for tasks such as demosaicing, denoising, and color correction. Initially, deep learning models replaced individual tasks~\cite{gharbi2016,dncnn,fc4}. Later, end-to-end networks like PyNet~\cite{pynet} emerged to directly map noisy RAW data (\eg, from smartphones) to high-quality color images (\eg, from DSLR). While these early models were computationally expensive, recent challenges~\cite{challenges} have explicitly incorporated complexity as an evaluation metric. This has led to the development of lightweight architectures, such as MicroISP~\cite{microisp} and GRENet~\cite{grenet}, which balance computational efficiency and image fidelity, making them suitable for real-time applications on resource-constrained devices.

Embedding a watermark at the acquisition stage, at sensor-level, has long been explored using traditional methods to ensure provenance, either passively~\cite{prnu,1465838} or actively~\cite{blythe2004,6213527}. Within the deep learning framework, a naive approach cascades an ISP with an off-the-shelf watermark encoder. However, this comes with two drawbacks, on one hand it introduces an additional network, yet lightweight encoders remain understudied~\cite{lightmark}. ON the second hand, it produces an intermediate unwatermarked image, which an attacker could intercept. Alternatively, embedding the message into the RAW data~\cite{RAWIW,DRAW} avoids this intermediate image. However, this way, the message is only designed to survive the ISP and does not contribute to the rendering. These approaches overlook a key property of learned ISPs: the RGB output is not uniquely defined, as the rendering itself is learned. Unlike conventional cover images, the outputs can thus be shaped to carry the message rather than being perturbed afterward.

\begin{figure*}[t]
\centerline{\includegraphics[width=1.0\textwidth]{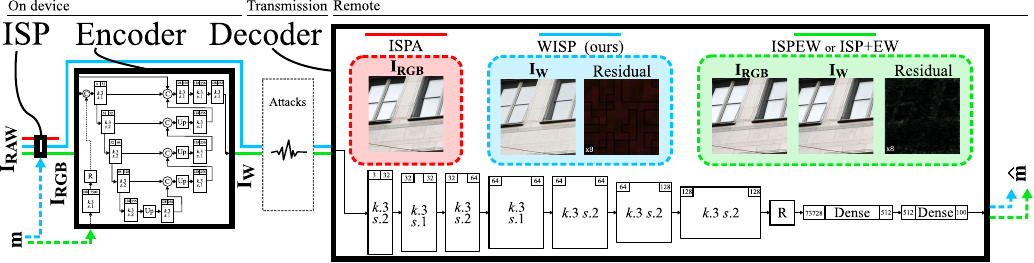}}
\caption{Representation of the different training pipelines compared. The surfaces of ISP, Encoder and Decoder are proportional to their number of parameters. The number of channels of each convolutional layer is indicated in the corners while \textit{k} and \textit{s} represent the kernel size and the stride, respectively. ISP architecture is explained in \cite{grenet}.}
\label{fig:1}
\end{figure*}

In this paper, we leverage this flexibility by proposing Watermark ISP (WISP), a single end-to-end CNN that processes jointly rendering and watermarking to maps RAW data directly to a watermarked RGB image, without any watermark-free reconstruction. Beyond preventing data leakage of unwatermarked content, WISP eliminates the need for a dedicated encoder and drastically reduces the number of parameters in a secured rendering pipeline, paving the way for on-device integration. Our main contributions are:

\begin{itemize}
  \item A joint RAW-to-watermarked-RGB model that embeds 100-bit messages with only 17k parameters;
  \item Near-baseline rendering quality (\ie, unwatermarked ISP) with robustness to JPEG, noise, and color distortions;
  \item A comparison against cascaded ISP and watermark baselines, confirming WISP's multi-modality.
\end{itemize}

\section{ISP message embedding}

This paper focuses on replacing a sequential ISP-Encoder model with WISP, our joint RAW-to-watermarked-RGB model. As the first work to propose a multi-modal rendering and watermarking model, we carefully define the compared configurations. We then present the selected architectures and detail the training procedure for such a dual task.

% For an input image of dimensions 4×H×W, we begin by reshaping the binary message m into a square matrix of size  $n×n$. We then apply two distinct expansion strategies to integrate the message into the input. In the spectral expansion, the reshaped message is repeated vertically $H// n$ times and horizontally $W//n$ times, creating a tiled version of the message across the input. In the spatial expansion, each pixel of the reshaped message is expanded vertically $H//n$ times and horizontally $W//n$ times, ensuring the message is spatially distributed across the input. To align the expanded messages with the RGGB input dimensions, we apply zero-padding where necessary. The final result is a concatenated input of dimensions $6×H×W$, as illustrated in Fig.~\ref{fig:2}. Changing the number of channels in the input compel to change th first layer the ISP. Even if it amost not change the number of parameters, we will call this adapted model ISPW.

\subsection{Compared configurations}

We introduce four configurations (cf. Fig.~\ref{fig:1}), each assessing a specific requirement for a comprehensive study:

% As we are the first to propose a multimodal model for both rendering and watermarking, we propose an internal benchmark with different configuration. \textbf{ISPA} corresponds to the ISP alone, here GRENet~\cite{grenet}. Only the taks of rendering is trained here, it will allows us to understand what impact had the message insertion on the image quality. Then our actual framekwork \textbf{ISPW}, the blue path in Fig.~\cite{fig:1}, will only use the ISP and the Decoder. Next we will study both \textbf{ISPEW} and \textbf{ISP+EW},both are sequential framework (green path) with GRENet and StegaStamp encoder. However, \textbf{ISPEW} is trained so the ISP and Encoder are optimized jointly for the rendering and the watermarking, increasing the expressively dedicated to the Encoder as described in~\cite{wifs}.On the contrary, \textbf{ISP+EW} are two sequential specialized models.
\begin{itemize}
    \item ISPA (red path  {\color{red} \rule{0.3cm}{3pt}}): ISP Alone, to assess baseline rendering quality without watermarking considerations.
    \item ISP+EW (green path {\color{green} \rule{0.3cm}{3pt}}): Sequential models with an ISP and an encoder, trained separately as specialized models for a baseline comparison on the robustness.
    \item ISPEW (green path {\color{green} \rule{0.3cm}{3pt}}): Sequential models with an ISP and an encoder, jointly fine-tuned with rendering and watermarking losses, increasing the rendering  expressivity.
    \item WISP (blue path {\color{mycustomcolor} \rule{0.3cm}{3pt}}): Uses only WISP to render and embed $\mathbf{m}$, without any explicit encoder.
\end{itemize}

\begin{figure}[h]
\centerline{\includegraphics[width=1.0\linewidth]{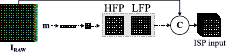}}
\caption{Message embedding in ISP input method.}
\label{fig:2}
\end{figure}

\begin{figure*}[t!]
\centering
{\setlength{\tabcolsep}{1.5pt}
\begin{tabular}{ccccccccccc}
\autospy{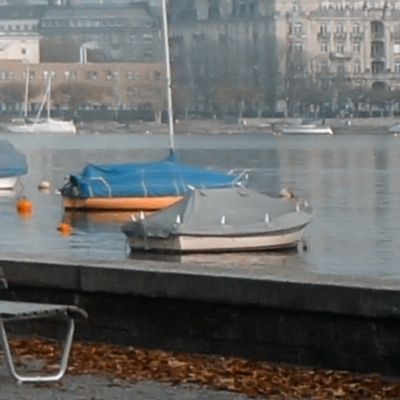}{3}{0.6cm}{0.21}{0.11}{0.09\textwidth}{0}{red}&
\autospy{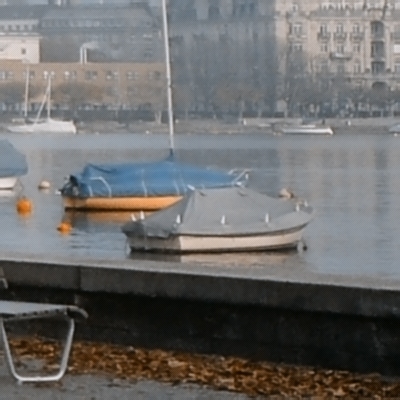}{3}{0.6cm}{0.21}{0.11}{0.09\textwidth}{0}{red}&
\autospy{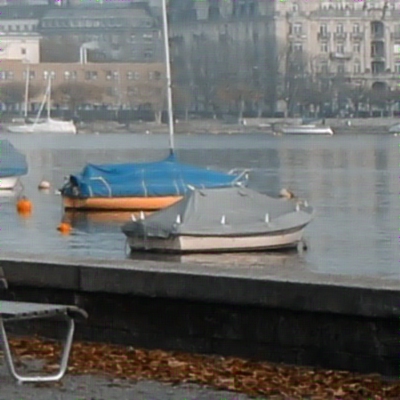}{3}{0.6cm}{0.21}{0.11}{0.09\textwidth}{0}{red}&
\autospy{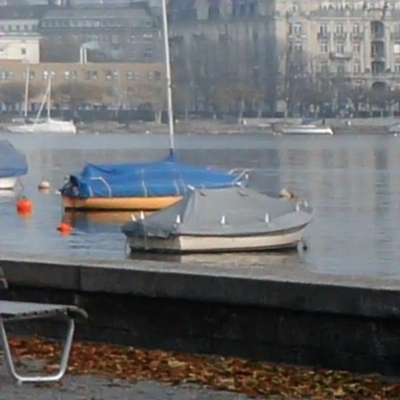}{3}{0.6cm}{0.21}{0.11}{0.09\textwidth}{0}{red}&
\autospy{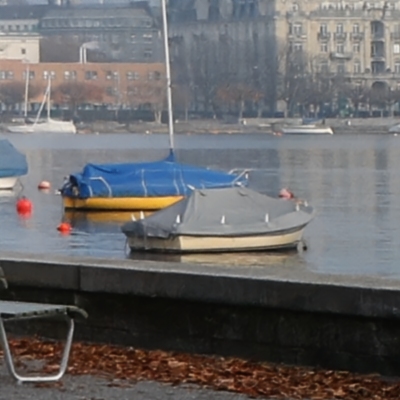}{3}{0.6cm}{0.21}{0.11}{0.09\textwidth}{0}{red}&&
\autospy{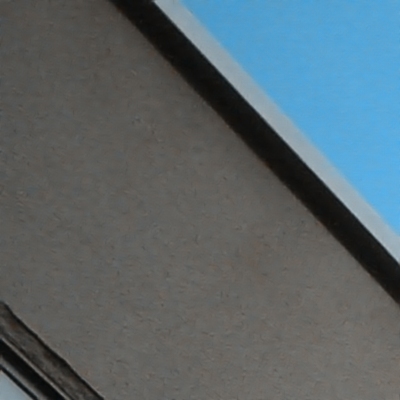}{3}{0.7cm}{0.36}{0.36}{0.09\textwidth}{0}{red}&
\autospy{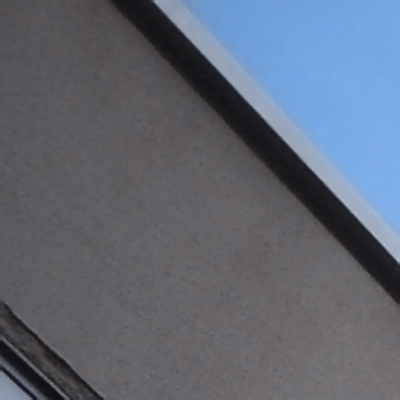}{3}{0.7cm}{0.36}{0.36}{0.09\textwidth}{0}{red}&
\autospy{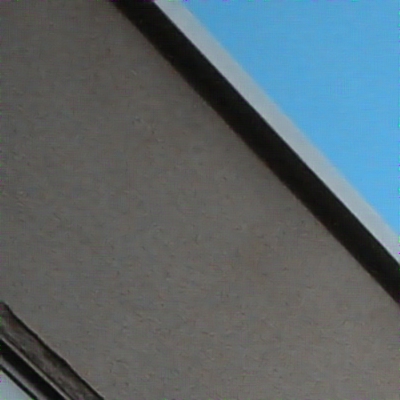}{3}{0.7cm}{0.36}{0.36}{0.09\textwidth}{0}{red}&
\autospy{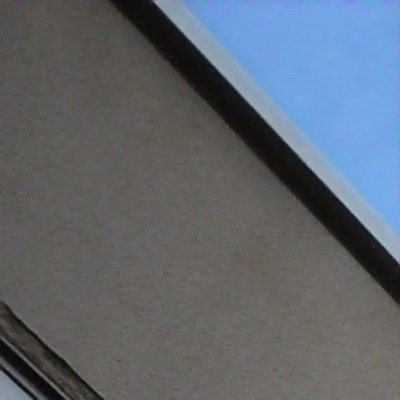}{3}{0.7cm}{0.36}{0.36}{0.09\textwidth}{0}{red}&
\autospy{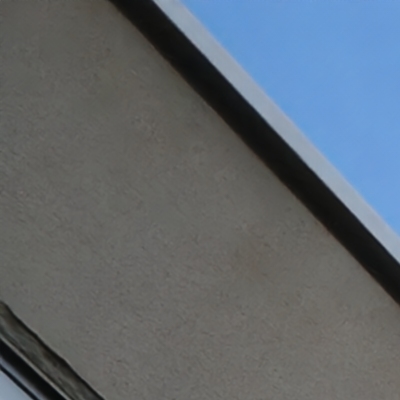}{3}{0.7cm}{0.36}{0.36}{0.09\textwidth}{0}{red}\\

\autospy{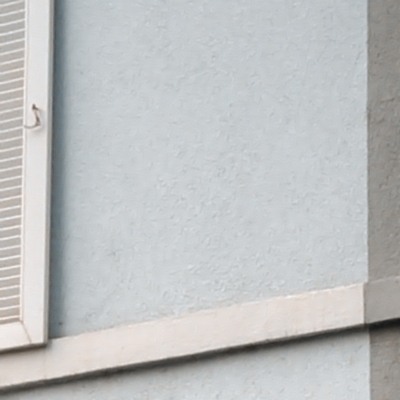}{3}{0.7cm}{0.31}{0.31}{0.09\textwidth}{0}{red}&
\autospy{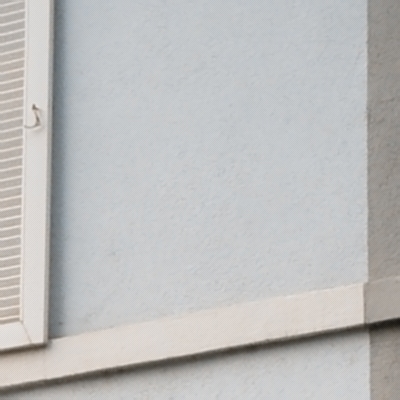}{3}{0.7cm}{0.26}{0.26}{0.09\textwidth}{0}{red}&
\autospy{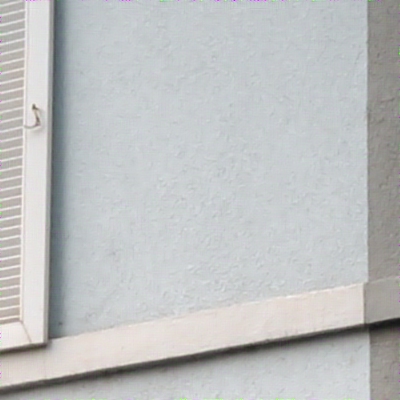}{3}{0.7cm}{0.21}{0.21}{0.09\textwidth}{0}{red}&
\autospy{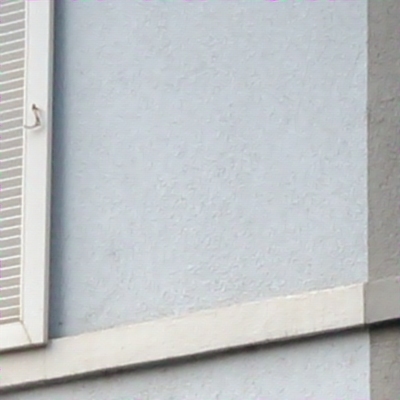}{3}{0.7cm}{0.21}{0.21}{0.09\textwidth}{0}{red}&
\autospy{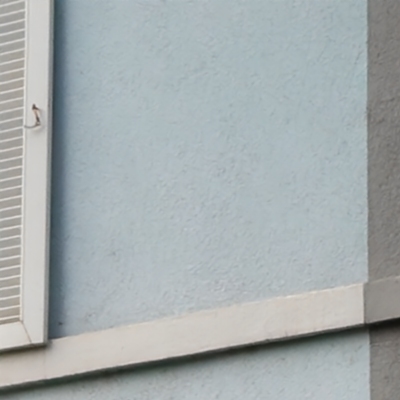}{3}{0.7cm}{0.21}{0.21}{0.09\textwidth}{0}{red}&&
\autospy{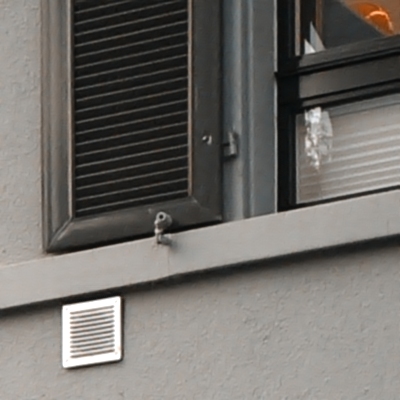}{3}{0.7cm}{0.21}{0.21}{0.09\textwidth}{0}{red}&
\autospy{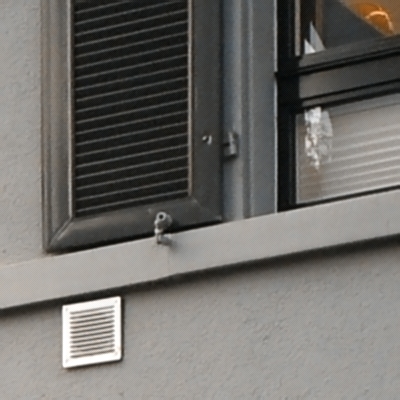}{3}{0.7cm}{0.21}{0.21}{0.09\textwidth}{0}{red}&
\autospy{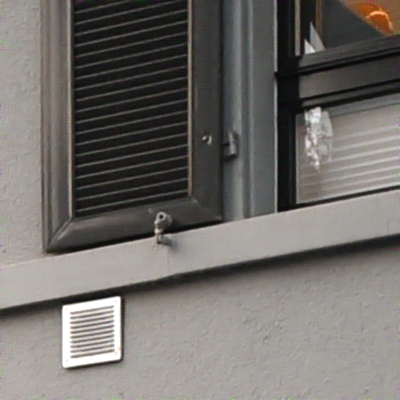}{3}{0.7cm}{0.21}{0.21}{0.09\textwidth}{0}{red}&
\autospy{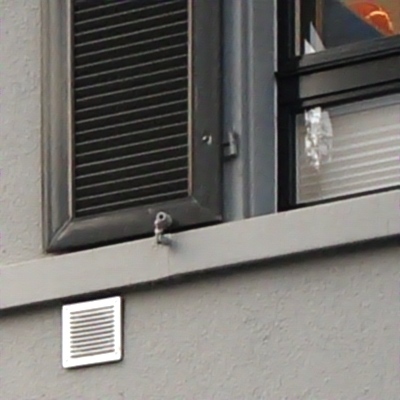}{3}{0.7cm}{0.21}{0.21}{0.09\textwidth}{0}{red}&
\autospy{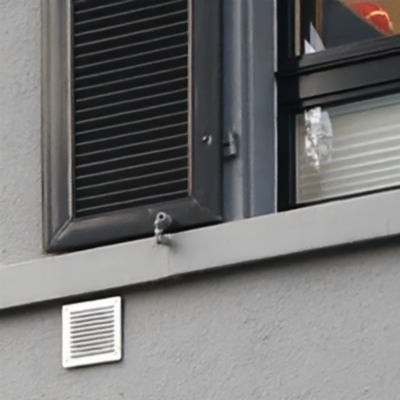}{3}{0.7cm}{0.21}{0.21}{0.09\textwidth}{0}{red}\\

\autospy{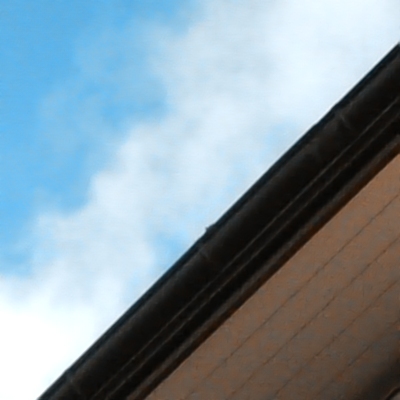}{3}{0.7cm}{0.21}{0.21}{0.09\textwidth}{0}{red}&
\autospy{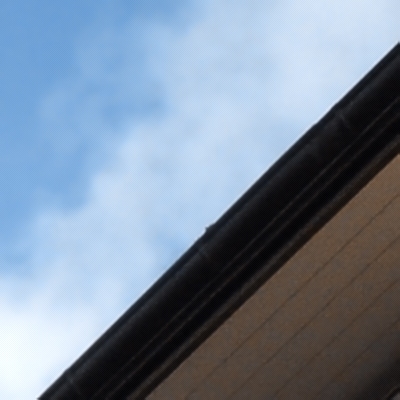}{3}{0.7cm}{0.21}{0.21}{0.09\textwidth}{0}{red}&
\autospy{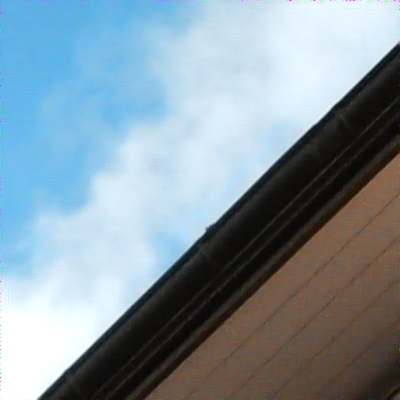}{3}{0.7cm}{0.21}{0.21}{0.09\textwidth}{0}{red}&
\autospy{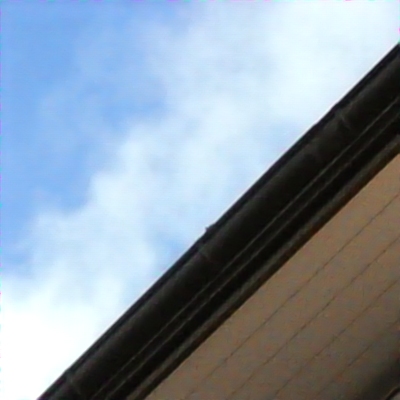}{3}{0.7cm}{0.21}{0.21}{0.09\textwidth}{0}{red}&
\autospy{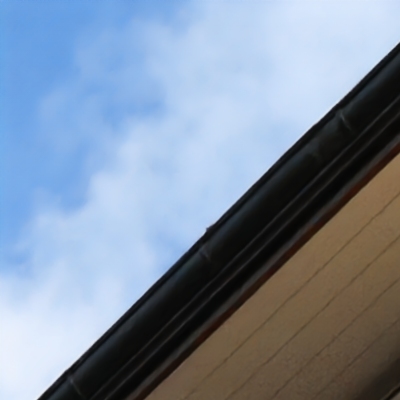}{3}{0.7cm}{0.21}{0.21}{0.09\textwidth}{0}{red}&&
\autospy{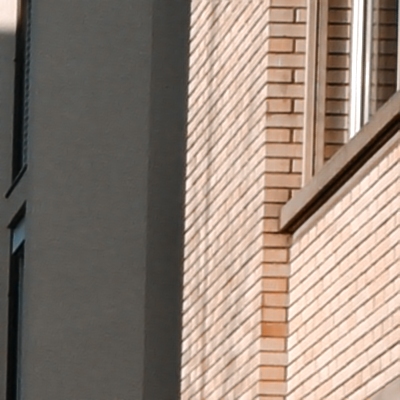}{3}{0.7cm}{0.21}{0.21}{0.09\textwidth}{0}{red}&
\autospy{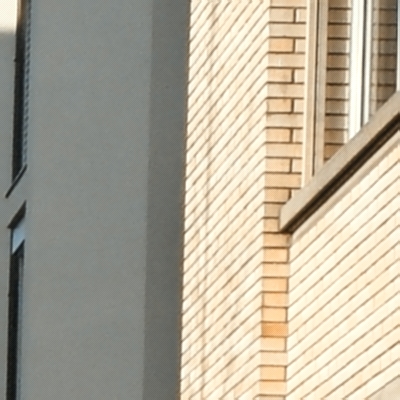}{3}{0.7cm}{0.21}{0.21}{0.09\textwidth}{0}{red}&
\autospy{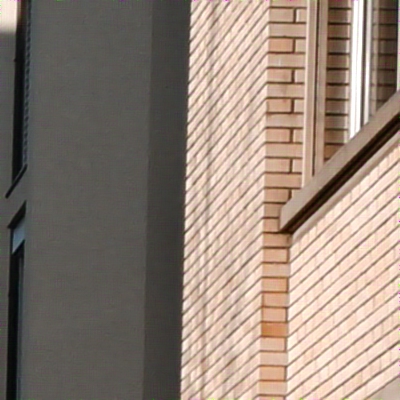}{3}{0.7cm}{0.21}{0.21}{0.09\textwidth}{0}{red}&
\autospy{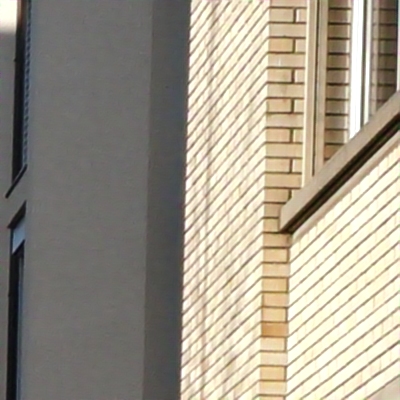}{3}{0.7cm}{0.21}{0.21}{0.09\textwidth}{0}{red}&
\autospy{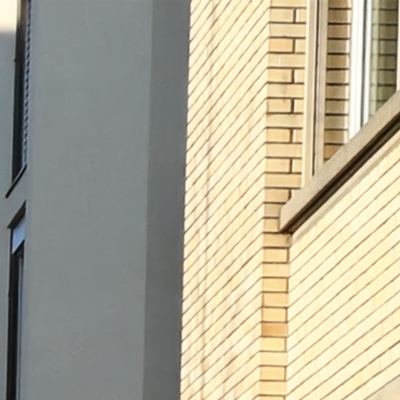}{3}{0.7cm}{0.21}{0.21}{0.09\textwidth}{0}{red}\\

\scriptsize{ISPA}&\scriptsize{WISP}&\scriptsize{ISP+EW}& \scriptsize{ISPEW} & \scriptsize{Reference} && \scriptsize{ISPA}&\scriptsize{WISP}&\scriptsize{ISP+EW}& \scriptsize{ISPEW} & \scriptsize{Reference}\\
\end{tabular}}
\caption{Visual comparison of $\mathbf{I_W}$ rendered by the different configurations ($\mathbf{I_{RGB}}$ for ISPA). Zooms focus on the visual artifacts created by each configuration.}
\label{fig:3}
\end{figure*}

In classical post-processing watermarking, messages are typically pre-processed (\eg, encoded or transformed) before being fed into the embedding model~\cite{stegastamp}, introducing additional computational overhead. To address this, we directly embed the reshaped message $\mathbf{m}$ into the ISP's input as shown in Fig.~\ref{fig:2}. While the message still requires some pre-processing before being fed into the ISP, we avoid introducing any dedicated learned parameters for this purpose. Instead, we leverage the inherent structure of ISP, which typically process RAW signals reshaped into a 4-channel RGGB input (following the Bayer pattern). Inspired by Xu et al.~\cite{invismark}, we reshape the 1D binary vector $\mathbf{m}$ into a 2D array that we tile and extend (upsample) to match the size of the other channels. This allow the model to embed $\mathbf{m}$ as either a Low-Frequency Pattern (LFP), a High-Frequency Pattern (HFP), or both. With this dual, versatile approach, the model can adapt to exploit either one or both patterns for robust watermarking depending on the considered attacks. This approach introduces minimal additional parameters, modifying only the input representation and the first convolution layer of the ISP. However, for this preliminary study, despite this flexibility, we do not include cropping attacks during training. We believe this leads the model to prioritize the LFP.

\subsection{Architecture choice}

Our study involves three models: an ISP, a watermark encoder, and a watermark decoder. For watermarking, we build on StegaStamp~\cite{stegastamp}, whose robustness and versatility have been widely confirmed~\cite{waves,medicalStega}. Moreover, StegaStamp is trained with a differentiable distortion pipeline (including color shifts, noise, and JPEG compression), which we reuse directly to train our configurations. The encoder serves only for the cascaded baselines, while the decoder is shared by all approaches. Although this decoder is large, it does not need to run on the device. As shown in Fig.~\ref{fig:1}, message extraction is performed by a verifying party, which is not resource-constrained.

For the ISP, we adapt GRENet~\cite{grenet} to balance complexity and quality. GRENet requires only 17k parameters while reaching 20.6~dB PSNR on the ZRR~\cite{zrr} dataset. This rendering quality is critical for watermarking: an ISP producing visible artifacts would give the joint model an easy shortcut, such as disguising the message as rendering artifacts.

\subsection{Training of WISP}

Rather than fine-tuning pre-trained, specialized models for the dual task, we train the pipeline from scratch. We follow a three-stage training protocol~\cite{WAM} to ensure effective learning of both watermarking and rendering.
First, the decoder is trained to retrieve $\mathbf{m}$ from the ISP input. If we attempt to train the rendering task simultaneously at this stage, we observe that the decoder quickly collapses to a all-zero message. Therefore, we initially train the ISP and decoder using a single loss focused on $\mathbf{m}$ retrieval. Following standard practices~\cite{WAM,stegastamp,invismark}, we use Binary Cross-Entropy (BCE) as initial loss:

$$L_1 = BCE(\mathbf{m},\hat{\mathbf{m}}).$$
%evaluation metrics saturate at low values
In the second stage, we introduce the rendering objective while maintaining watermark retrieval. In classical post-processing watermarking, this stage typically involves self-supervised learning, where the watermarked image must remain visually close to the cover input. However, in our case, no cover image exists as we are generating the watermarked image $\mathbf{I_{W}}$ from RAW sensor data. RAW-to-RGB models are typically trained in a supervised manner, with high-quality RGB images as target for RAW input. We adopt this paradigm for our task and use the dedicated ZRR dataset~\cite{zrr}. However, due to misalignments and optical differences between the RAW and RGB images in the dataset, the dynamic range of evaluation metrics tends to be limited~\cite{grenet}. To address this, we use an alternative version of the dataset in which RAW images are rendered using ISPDiffuser~\cite{ispdiffuseur}, a state-of-the-art unconstrained ISP model, to create $\mathbf{I_{RGB}^*}$ targets. This allows for more consistent comparisons between configurations. To balance rendering quality and $\mathbf{m}$ retrieval, we use a weighted combination of losses from GRENet~\cite{grenet} training:

 $$L_2 = \lambda_1 RMSE(\mathbf{I_{W}} ,\mathbf{I_{RGB}^*}) + \lambda_2 VGG(\mathbf{I_{W}},\mathbf{I_{RGB}^*}) $$ 
 $$+ \lambda_3 GRID(\mathbf{I_W},\mathbf{I_{RGB}^{*}}) + \lambda_4 BCE(\mathbf{m},\hat{\mathbf{m}}).$$

Finally, in the third stage, we introduce attack robustness. While $\mathbf{m}$ is robust to the ISP pipeline, it may fail under common distortions like JPEG compression. To address this, we follow the protocol of StegaStamp~\cite{stegastamp} and gradually introduce attacks between the ISP and decoder. %The selection of attacks is based on the model's objective. For our configuration, we prioritize real-world distortions that commonly occur during image sharing and transmission as JPEG compression (applied as soon as an image is shared), Noise (introduced during transmission), and Color/histogram modification (alter the image's appearance for aesthetic). While these attacks do not cover all possible distortions, they are consistent with the evaluation protocol of StegaStamp~\cite{stegastamp}, thus ensuring a fair comparison. For this stage, we keep the precedent loss : $L_3 = L_2$.
The attack selection aligns with distortions that commonly occur in image storing, transmission and sharing such as JPEG compression, noise, and color/histogram modification (altering the image’s appearance for aesthetic reasons). While these attacks do not cover all possible distortions, they are consistent with the evaluation protocol of StegaStamp~\cite{stegastamp}, thus ensuring a fair comparison. For this stage, we keep the precedent loss: $L_3$=$L_2$.

\section{Experimental results}

In this section, we compare the different configurations on our defined requirements, except for capacity, which we fix to 100 bits as in~\cite{stegastamp}. We take the StegaStamp pretrained weights from~\cite{stegapytorch}. Our images are $400\times400$ patches, dictated by the fixed input size of the StegaStamp decoder, giving a payload of 0.0006 bpp. We begin with a quantitative and qualitative study of rendering quality, followed by an evaluation of $\mathbf{m}$ robustness against the selected attacks. Finally, we analyze the computational complexity of the different models.

\subsection{IQA assessment}

\begin{table}[b]
\caption{Objective comparison between $I_{W}$ from the different configurations and $I_{RGB}^*$ using metrics from pyiqa~\cite{pyiqa}.}
\begin{adjustbox}{width=\linewidth}
\begin{tabular}{llcccccc}
\hline
\multicolumn{1}{c}{\textbf{Method}} &  & \textbf{PSNR (dB)} & \textbf{SSIM} & \textbf{LPIPS ($\downarrow$)} & \textbf{MUSIQ} & \textbf{\#param (k)} & \textbf{capacity (\#bits)}\\ \hline
\textbf{ISPA} &  & 27.31 & 0.965 & 0.097 & 47.81 & 16.9 & 0\\
\textbf{WISP} &  & 27.44 & 0.962 & 0.093 & 45.23 & 17.2 & 100\\
\textbf{ISPEW} &  & 27.74 & 0.966 & 0.092  & 45.66 & 1986.3 & 100\\
\textbf{ISP+EW} & & 26.89 & 0.959 & 0.100 & 44.67 & 1986.3 & 100\\ \hline
\end{tabular}
\end{adjustbox}
\label{tab:1}
\end{table}

The rendering quality is objectively assessed in Tab.~\ref{tab:1}. We use classic full-reference Image Quality Assessment (IQA) metrics, including PSNR, SSIM~\cite{ssim}, and LPIPS~\cite{lpips}. Relying solely on full-reference metrics might be misleading, since watermarking inherently deviates the rendered image from the target. Therefore, we also employ a no-reference IQA score, MUSIQ~\cite{musiq}, to better capture the overall perceptual quality of the rendered images. Due to its higher expressiveness, ISPEW outperforms all other configurations across all metrics except for MUSIQ, where ISPA dominates, since it embeds no message. Comparing WISP to ISPA, we observe that the metrics corresponding to training losses (\ie,  PSNR-RMSE and LPIPS-VGG) are improved with watermarking. We indeed observed that the $\mathbf{m}$ embedding acts as a noise injection, which reduces the overfitting during our training. This does not benefit other metrics, as SSIM and MUSIQ are degraded. As expected, ISP+EW degrades all the metrics when compared to ISPA. Indeed, the addition of the watermark, which is not trained alongside a rendering task, likely shifts $\mathbf{I_{W}}$ away from the $\mathbf{I_{RGB}^*}$ distribution. This objective evaluation is supplemented by visual examples illustrated in Fig.~\ref{fig:3}. The rendering is indeed improved with ISPEW which yields closer colors to the reference. We also see the different artifacts introduced by the watermarking, high-frequency noises for ISPEW and ISP+EW, and checkerboard patterns for WISP.

% \begin{table}[h]
% \caption{Objective comparison between $I_{RGBW}$ from the different configurations and $I_{RGB}^*$ using metrics from pyiqa~\cite{}.}
% \begin{tabular}{llccccc}
% \hline
% \multicolumn{1}{c}{\textbf{Method}} &  & \textbf{PSNR (dB)} & \textbf{SSIM} & \textbf{LPIPS ($\downarrow$)} &\textcolor{red}{\textbf{$\Delta$E ($\downarrow$)}} & \textbf{MUSIQ} \\ \hline
% \textbf{ISPA} &  & 27.31 & 0.965 & 0.097 & 5.66 & 47.81 \\
% \textbf{ISPW} &  & 27.44 & 0.090 & 0.093 & 5.11 & 45.23 \\
% \textbf{ISPEW} &  & 27.74 & 0.966 & 0.092 & 5.21 & 45.66  \\
% \textbf{ISP+EW} & & 26.89 & 0.959 & 0.100 & 6.74 & 44.67 \\ \hline
% \end{tabular}
% \label{tab:1}
% \end{table}

\subsection{Robustness Assessment - embedding study}

{\setlength{\tabcolsep}{1.5pt}
\begin{figure}[h]
\begin{tabular}{ccccc}
\multicolumn{5}{c}{\includegraphics[width=1.0\linewidth]{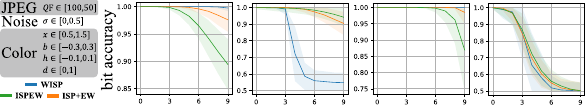}} \\
%\multicolumn{5}{c}{\includegraphics[width=0.9\linewidth]{images/robustness_comparaison_2.pdf}} \\
% \includegraphics[width=0.19\linewidth]{images/figure_i/legend.pdf}&  
% \includegraphics[width=0.19\linewidth]{images/figure_i/noise_rob.pdf}&  
% \includegraphics[width=0.19\linewidth]{images/figure_i/jpeg_rob.pdf}&  
% \includegraphics[width=0.19\linewidth]{images/figure_i/color_rob.pdf}&  
% \includegraphics[width=0.19\linewidth]{images/figure_i/combined_rob.pdf}\\

\autospy{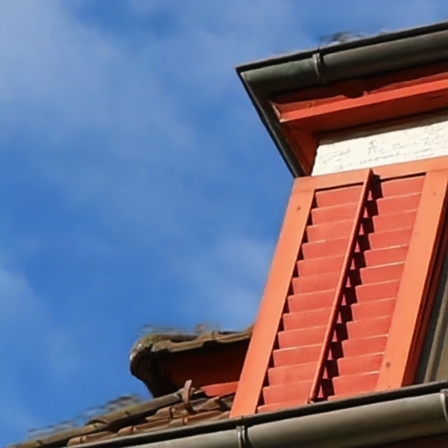}{3}{0.8cm}{0.21}{0.21}{0.19\linewidth}{0}{red}&
\autospy{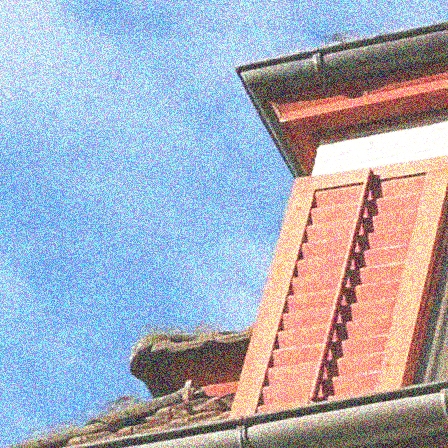}{3}{0.8cm}{0.21}{0.21}{0.19\linewidth}{0}{red}&
\autospy{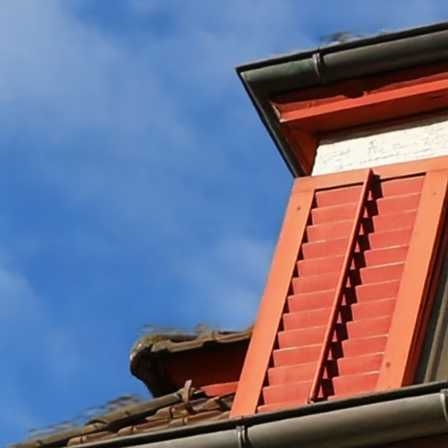}{3}{0.8cm}{0.21}{0.21}{0.19\linewidth}{0}{red}&
\autospy{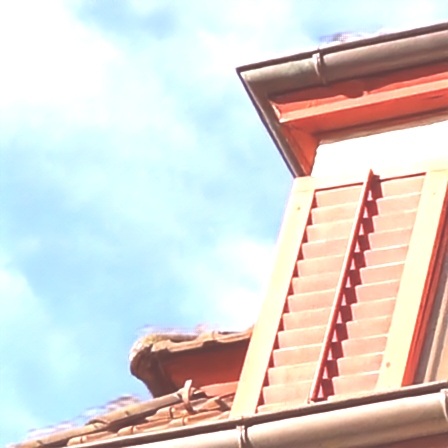}{3}{0.8cm}{0.21}{0.21}{0.19\linewidth}{0}{red}&
\autospy{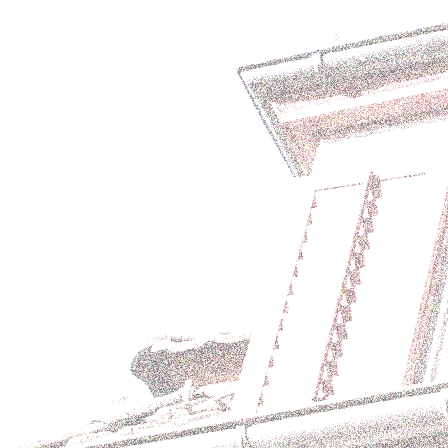}{3}{0.8cm}{0.21}{0.21}{0.19\linewidth}{0}{red}\\
\small{Reference} & \small{Noise} & \small{JPEG} & \small{Color} & \small{Combined}
\end{tabular}
\caption{Robustness assessment, with the visual impact of each attack. The x-axes index the attack strength, sampled linearly over its range.}
\label{fig:4}
\end{figure}}

We show the evolution of $\mathbf{m}$ robustness in Fig.~\ref{fig:4} against the attacks proposed in~\cite{stegastamp}, along with the visual representation of each attack at its maximum strength. WISP matches the robustness of sequential models except with JPEG where we observe a significant drop for a strength above 4 (Quality Factor QF=75 with libjpeg~\cite{ijg_libjpeg}). Notably, we improve the robustness against color attacks, likely thanks to the WISP pipeline, which itself represents a color and histogram attack.

\begin{figure}[h!]
{\setlength{\tabcolsep}{1.5pt}
\begin{tabular}{ccccccc}
\scriptsize{Rendering 1}&\scriptsize{Rendering 2}& \scriptsize{Reference} && \scriptsize{Rendering 1}&\scriptsize{Rendering 2}& \scriptsize{Reference} \\

\includegraphics[width=0.15\linewidth]{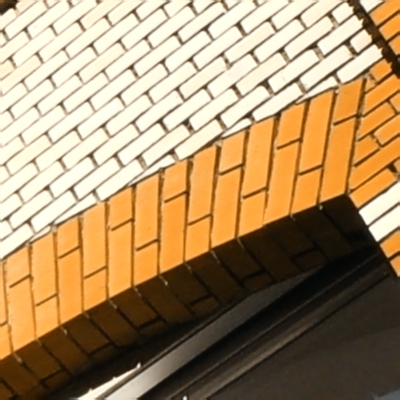}&  
\includegraphics[width=0.15\linewidth]{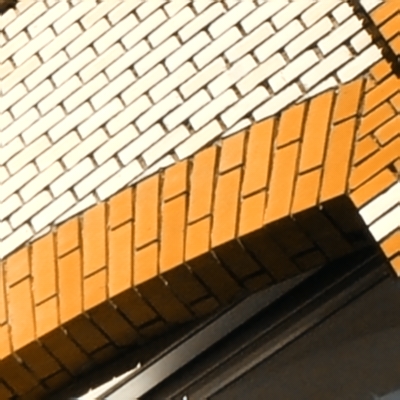}&  
\includegraphics[width=0.15\linewidth]{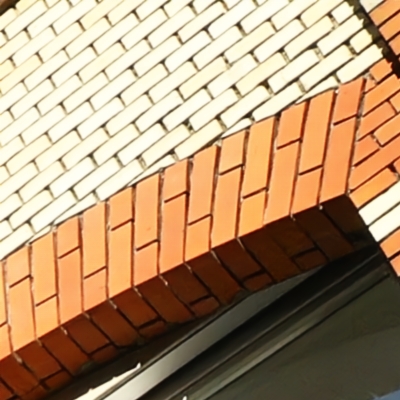}&  
&
\includegraphics[width=0.15\linewidth]{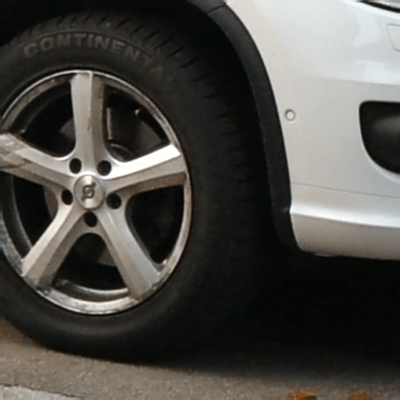}&  
\includegraphics[width=0.15\linewidth]{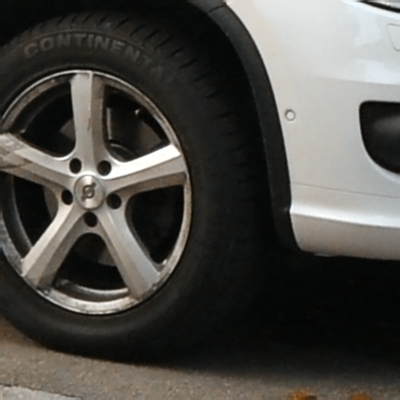}&   
\includegraphics[width=0.15\linewidth]{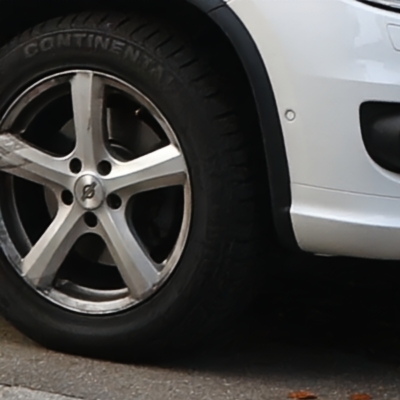}\\

\includegraphics[width=0.15\linewidth]{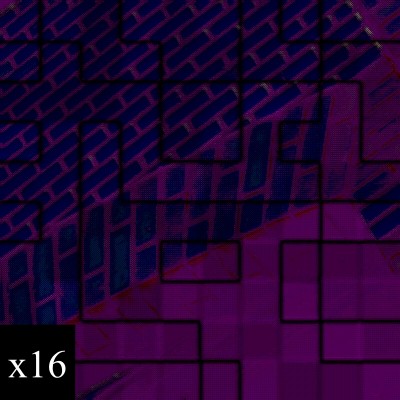}&  
\includegraphics[width=0.15\linewidth]{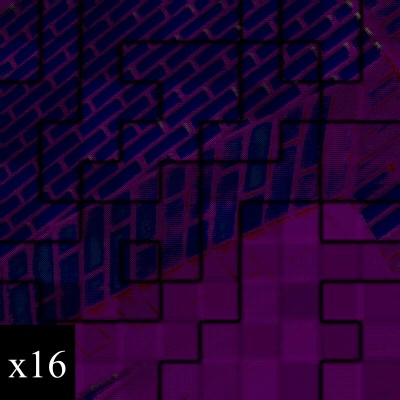}&  
\includegraphics[width=0.15\linewidth]{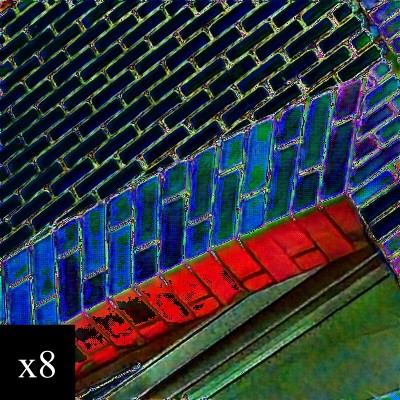}&  
&
\includegraphics[width=0.15\linewidth]{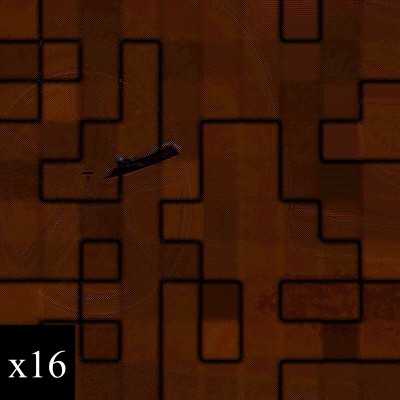}&  
\includegraphics[width=0.15\linewidth]{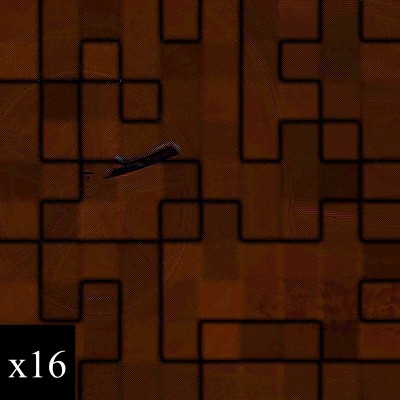}&   
\includegraphics[width=0.15\linewidth]{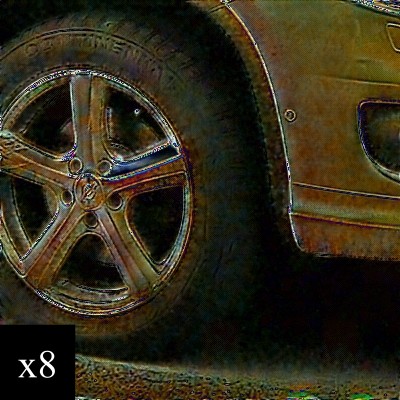}\\

\scriptsize{Residual 1}&\scriptsize{Residual 2}& \scriptsize{Res. ref} && \scriptsize{Residual 1}&\scriptsize{Residual 2}& \scriptsize{Res. ref} \\

\end{tabular}}
\caption{Study of artificial residuals obtained as the difference of first-row images with average rendering over 100 different messages. }
\label{fig:5}
\end{figure}

As we do not have a proper cover, we average 100 renderings of the same image using different messages to create the artificial residuals shown in Fig.~\ref{fig:5}. The resulting residual clearly exhibits the LFP edges without any trace of the spectral one. Moreover, if we modify the input message only in the HFP, we observe no modification on the robustness. In contrast, modifying the LFP is impactful, confirming that the $\mathbf{m}$ embedding mainly relies on the LFP. Additionally, we can visually assess that there is no visual difference between two renderings of the same image with different messages. Per-image (\ie, with variable messages) standard deviation is only 0.11 dB in PSNR and 0.22 in the MUSIQ score.%We also examine the impact messages have on the final rendering. 

\subsection{Complexity Assessment}

\begin{table}[t]
\caption{Complexity metrics comparison for each model used on $400\times400$ patches (size-dependent encoder-decoder). }
\begin{adjustbox}{width=\linewidth}
\begin{tabular}{lcccc}
\hline
\textbf{Model} & \textbf{\#param. M} & \textbf{\#MAC pp}  & \textbf{Mem. footprint (MB)} & \textbf{latency RTX4090 (ms) } \\ \hline
\textbf{ISPA} & 0.02 & 8688 &   145.64 & 11.51 $\pm$ 2.13\\
\textbf{WISP} & 0.02 & 8750 &  146.08 & 11.28 $\pm$ 1.52 \\
\textbf{Encoder}& 1.97 & 74000 &  248.84 & 3.48 $\pm$ 0.39 \\
\textbf{ISPEW}& 1.99 & 82688 &  250.72 & 14.75 $\pm$ 2.78 \\
\textbf{ISP+EW}& 1.99 & 82688 &  250.72 & 14.75 $\pm$ 2.78 \\
\textbf{Decoder}& 11.45 & 7062 &  58.36 & 1.56 $\pm$ 0.14 \\ \hline
\end{tabular}
\end{adjustbox}
\label{tab:2}
\end{table}

We compare model complexity in Tab.~\ref{tab:2} using parameter count, Multiply-ACcumulates (MACs) per pixel, memory footprint, and GPU latency. Embedding $\mathbf{m}$ in the ISP implies almost no overhead: WISP adds a negligible number of parameters to ISPA, requires only 0.7\% more MACs, and exhibits no measurable latency difference. Compared to a standalone StegaStamp encoder, WISP reduces parameters by approximately $100\times$ but MACs only by $8.5\times$, as most GRENet convolutions operate at full resolution. The decoder (11.45\,M parameters) has the lowest MACs, as it mainly uses dense layers. Its cost is also less critical, as watermark extraction generally runs off-device (\eg, on a verification server). Memory footprint drops only by 41\%, far below the parameter reduction. This might be because inference memory is dominated by local memory, not model weights, and the network must restore full input resolution, keeping intermediate feature maps large. While WISP does not involve latency overhead compared to ISPA, it is slower than Encoder on GPU despite requiring fewer MACs, as it is composed of customized layers. In a practical hardware design, considering a rolling shutter pipelined processing in which all layers are computed on a batch of few image lines at a time, WISP's small weight set (0.02\,M parameters) could eventually be stored entirely on-chip. %Only line buffers would then be needed instead of full-resolution feature maps, reducing both peak memory and latency.

%Inference memory is dominated by activations rather than weights, and since the network must restore the full input resolution, its intermediate feature maps remain large; reducing the number of latent channels helps only partially. WISP is also slower than the encoder on GPU despite requiring fewer MACs, as GRENet is not a plain stack of convolutions and our PyTorch implementation is not optimized; it nonetheless remains faster than running ISPA followed by the encoder ($\approx$15\,ms). Both figures, however, reflect a layer-by-layer GPU execution. On a dedicated ASIC, WISP's small weight set (0.02\,M parameters) could be stored entirely on-chip, enabling line-based processing in which all layers are computed on a few image lines at a time. Only line buffers would then be needed instead of full-resolution feature maps, reducing both peak memory and latency.

% \begin{table}[]
% \begin{tabular}{l|l}
%  & 
% \end{tabular}
% \end{table}

% \begin{figure}[h]
% \centerline{\includegraphics[width=1.0\linewidth]{images/figure_j/test_une_seul_ligne.pdf}}
% \caption{Metrics variations for differents messages on 4 different images(a). Variations in rendering and roobustness with different message channel activated (b).}
% \label{fig:}
% \end{figure}

\section*{Conclusion}

This work introduces WISP, a novel end-to-end RAW-to-watermarked-RGB framework that merges watermark embedding and ISP pipeline into a single, lightweight model. By leveraging the multi-modal capabilities of a deep learning-based ISP (GRENet), we achieved 100-bit watermark embedding with only 17k parameters, significantly reducing computational limitations related to a sequential ISP-watermarking. Our experimental results demonstrate that WISP maintains rendering quality close to unwatermarked baselines (\eg, +0.13 dB in PSNR, MUSIQ score of 45.23) while providing robustness against JPEG compression (despite the drop), noise, and color distortions. Expanding robustness evaluations to include cropping and other real-world attacks is the next step, particularly to fully assess the capabilities of the proposed framework. Future work will also explore the practical integration of WISP-like architectures into image sensors. This work paves the way for secure, lightweight, and on-device image provenance solutions, aligning with the growing demand for trustworthy multimedia systems in edge computing environments.

\bibliographystyle{IEEEtran}
\bibliography{references}

\end{document}